%% file: main.tex
\documentclass[11pt]{article}
\usepackage{mahasamut}
\begin{document}
\makereporttitle
  {Chao Phraya ASR}
  {Open Thai and Isan Speech Recognition from Public Data}
  {Phurinat Polasa\textsuperscript{1}, Thanapon Thanadunpremdet\textsuperscript{1}, Pattarapol Vanitchayakitpaiboon\textsuperscript{1},\par
   Phatthanasak Kraiduang\textsuperscript{1}, Kritpawit Soongswang\textsuperscript{1}, Narabodee Rodjananant\textsuperscript{1}, and Saksorn Ruangtanusak\textsuperscript{2}}
  {\textsuperscript{1}Mahasamut Lab, Thailand\qquad\textsuperscript{2}SCB DataX, Thailand}
  {\href{mailto:purinut1986@gmail.com}{purinut1986@gmail.com}, \href{mailto:thanaponchanal@gmail.com}{thanaponchanal@gmail.com}, \href{mailto:pattarapol.van@gmail.com}{pattarapol.van@gmail.com}, \href{mailto:poeurmessi67@gmail.com}{poeurmessi67@gmail.com},\par
   \href{mailto:konsoo@hotmail.com}{konsoo@hotmail.com}, \href{mailto:martnarabodee@gmail.com}{martnarabodee@gmail.com}, \href{mailto:saksorn.ruang@gmail.com}{saksorn.ruang@gmail.com}}
\begin{reportabstract}
\input{abstract}
\modelresources{https://huggingface.co/Mahasamut-Lab/chaophraya-asr-th-large}{https://huggingface.co/Mahasamut-Lab/chaophraya-asr-th-edge}
\end{reportabstract}
\input{body}
\FloatBarrier

\input{references}
\Needspace{6\baselineskip}
\input{appendix}

\FloatBarrier
\end{document}

%% file: abstract.tex
We describe Chao Phraya ASR, a 618M-parameter speech recogniser for Thai. It is obtained by fine-tuning Pathumma ASR RNNT 0.6B, an open Thai transducer, on 15,074 hours of public speech, most of which comes without a human transcript. Web and machine labels are kept when they agree with a teacher model or replaced when two teachers agree, and the spelling of a few frequent colloquial words is unified. The released weights interpolate between the starting and the fine-tuned model, with the interpolation weight chosen on development data. With greedy decoding the model reaches a weighted character error rate (CER) of 12.80\% on six public Thai test sets, against 14.55\% for the starting model and 13.47\% for VISAI OpenSpeech with beam search under the same scoring. Most of the improvement is on meeting speech and Isan dialect. On Isan, whose test speakers also appear in the training split we use, the CER falls from 7.44\% to 4.83\%; our Isan training labels use standard Thai spelling, and scored against that spelling the CER would be 2.33\%. Human-labelled recordings alone (2,354 hours, 885 of them Thai) already bring the weighted CER down to 13.03\%; the machine-labelled ones help mainly on online video, and unifying the spelling has no measurable effect on the weighted CER. A second run of the full recipe gives 12.82\%. Fine-tuning took 16 GPU-hours on H200 GPUs, whereas an earlier model that we trained from a multilingual checkpoint without Thai used about 130 GPU-hours and reached 13.93\%. The Thai ASR Leaderboard has since evaluated the model, including its private lecture set, and ranks it 11th of 62 systems and third among the open ones. Far-field meetings remain difficult at 44.11\% CER. A 110M-parameter version for CPUs reaches 14.77\%. We also document our search for test-set overlap and the test results that were known to us during development.

%% file: body.tex
\section{Introduction}

Several strong Thai speech recognisers have appeared recently, both with open weights \cite{r1,r2,r3,r4} and as commercial services, and a public leaderboard now scores them on a common set of tests \cite{r5}. The best open systems are within a few points of the best services. It is harder to tell from the published reports what makes one system better than another, since some are trained partly on private recordings and the contribution of individual training decisions is seldom measured.

Thai also has properties that make these decisions matter. Words are not separated by spaces, so systems are compared by character error rate, and many common words have both a standard and a colloquial spelling that sound the same or nearly so. A transcript can therefore be penalised for a spelling that a Thai reader would accept. Speakers switch to English terms in mid-sentence, and those may be written in either script. Most of the Thai speech that can be downloaded has no human transcript at all, which means that a large training set has to be built on machine labels.

In this paper we ask how much can be gained from public data and a small compute budget when training starts from a recogniser that already knows Thai. We take Pathumma ASR RNNT 0.6B \cite{r6}, filter about 16,000 hours of web and machine transcripts with two open Thai teachers, add 2,354 hours with human transcripts, fine-tune for 16 GPU-hours, and interpolate the result with the original weights. The resulting model, Chao Phraya ASR, lowers the weighted CER on six public test sets by 1.76 points relative to its starting point (95\% confidence interval 1.59 to 1.93) and is 0.67 points better than VISAI OpenSpeech \cite{r1} with beam search (0.40 to 0.94), although it decodes greedily and uses no language model.

All the data we add are public, and we give the hours, label origin and licence of every source together with the filtering rules. Because the test sets are public as well, we searched the training data for test material by text, by recording identity and by audio fingerprint, and Appendix A records which test scores we had seen when each decision was taken. We also train a 110M-parameter model for use on CPUs (Section 6.7). The weights are available at \url{https://huggingface.co/Mahasamut-Lab/chaophraya-asr-th-large} and \url{https://huggingface.co/Mahasamut-Lab/chaophraya-asr-th-edge}.

\section{Related work}

\textbf{Thai speech recognition.} Open Thai models include fine-tuned versions of Whisper \cite{r7,r8}, FastConformer transducers from NECTEC \cite{r6,r9} and from the Typhoon team \cite{r10,r11,r12}, and PoopeyASR, which predicts syllable-level units \cite{r2}. VISAI OpenSpeech is an encoder-decoder model for Thai, English and Chinese trained from scratch on 71,500 hours \cite{r1}. The work closest to ours is Pruksa v3.0 \cite{r4}, which fine-tunes the same Pathumma checkpoint on about 3,260 hours, does not use GigaSpeech 2, and also averages the result with the starting weights, in a 70/30 ratio. Its published weighted CER, obtained with beam search, is 12.10\%, which is lower than ours.

\textbf{Training on machine labels.} Self-training with the output of a recogniser is well established \cite{r13,r14}, and agreement between models is a common way to remove bad labels. Distil-Whisper discards clips on which the teacher and the original transcript differ too much \cite{r15}, and Typhoon ASR Edge compares three teachers \cite{r12}. Our filter follows the same idea with two teachers.

\textbf{Weight interpolation.} Interpolating fine-tuned weights with the starting point \cite{r16}, or averaging several fine-tuned models \cite{r17}, can preserve accuracy on data that differ from the fine-tuning set. In speech recognition the technique has been used against catastrophic forgetting \cite{r18}. A recent study cautions that models tuned towards a leaderboard can lose accuracy elsewhere, and that a validation set drawn from the training sources may fail to reveal it \cite{r19}. This applies to our own lecture proxy (Section 5.2), which is taken from YODAS, one of our training sources.

\section{Model}

\begin{figure}[!htbp]
\centering
\includegraphics[width=0.96\linewidth]{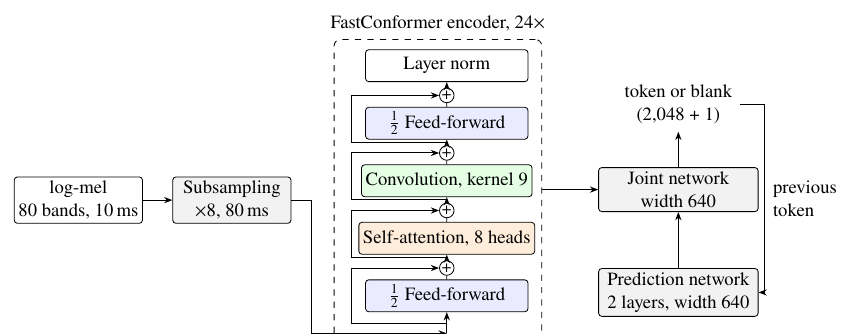}
\caption{Architecture of Chao Phraya ASR, unchanged from Pathumma ASR RNNT 0.6B \cite{r6}.}\label{figure:1}
\end{figure}

Chao Phraya ASR keeps the architecture and tokeniser of Pathumma ASR RNNT 0.6B, which is in turn based on Parakeet RNNT 0.6B \cite{r20}. The model is an RNN transducer \cite{r21} with a FastConformer encoder \cite{r22,r23}, shown in \hyperref[figure:1]{Fig. 1}. The input is 80-dimensional log-mel features computed every 10 ms. Convolutional subsampling by a factor of 8 gives one encoder frame per 80 ms, and 24 blocks follow, each with model dimension 1,024, 8 attention heads and a convolution kernel of 9. The prediction network has two recurrent layers of width 640, and the joint network also has width 640. Output units are 2,048 SentencePiece tokens \cite{r24} plus blank. The encoder holds 608M of the 618M parameters.

We decode greedily, emitting at most 10 symbols per frame. Recordings longer than 28 s are split at the quietest point between 12 and 28 s after the previous split, and each piece is decoded independently. Numbers are written out as words, English words appear in lower-case Latin script, and the output has no punctuation.

\section{Data}

\subsection{Sources}

\hyperref[table:1]{Table 1} lists the sources. After filtering there are 15,074 hours, 13,606 in Thai and 1,469 in English. Corpora with human transcripts account for 2,354 hours, and we use their labels as they are. The other 12,720 hours go through the filter of Section 4.2. Within this group, GigaSpeech 2 \cite{r25} and YODAS2-Sidon \cite{r26} are distributed with machine transcripts. WorldSpeech \cite{r27} comes with the official record of parliament, which is written by people but edited for reading. YODAS \cite{r28} has subtitles supplied by uploaders; we found those in the YODAS3 release unusable and ignored them. THAI-SER \cite{r29} provides scripts for some of its recordings, which we did not use.

Each source is sampled with a fixed weight, so small corpora such as LOTUSDIS \cite{r30} and the Isan corpus \cite{r31} are repeated many times during training. GigaSpeech 2 makes up 65\% of the kept hours but only 14.5\% of the audio seen by the model, while Isan rises from 0.2\% to 9.2\% and LOTUSDIS from 0.6\% to 5.8\%.

\subsection{Label filtering}

We transcribed the sources to be filtered with two teachers, Pathumma ASR RNNT 0.6B (\(T_1\)) and Pathumma FastConformer Large \cite{r9} (\(T_2\)). Let \(d(a,b)\) denote the CER between two transcripts after removing spaces and Latin letters, so that an English word written in Thai script by one side and in Latin script by the other does not by itself cause a rejection. \hyperref[table:2]{Table 2} gives the rule for each source. For sources whose own transcript is usable, we prefer that transcript and fall back on \(T_1\) when the two teachers agree closely. The sources without a usable transcript rely on teacher agreement alone. Every THAI-SER utterance was recorded by several microphones at once, and we assign the label from the closest microphone that passes the filter to all of them. Porjai \cite{r32} has human transcripts, and we used \(T_1\) only to detect misaligned clips in its Central and Korat parts. The Khummuang part was not transcribed by the teachers, so this check was not applied to it (see Section 7). In all sources, clips with fewer than 2 or more than 30 characters per second are removed. By duration, 95\% of GigaSpeech 2 and 40\% of YODAS3 survive.

\begin{table}[!htbp]
\centering
\caption{Training data before and after filtering, with the share of each source in the sampled clips and in the sampled audio. Audio shares are estimated from mean clip lengths. Licences are as stated on the dataset pages. Subtotals may differ from sums because of rounding.}\label{table:1}
\includegraphics[width=\linewidth]{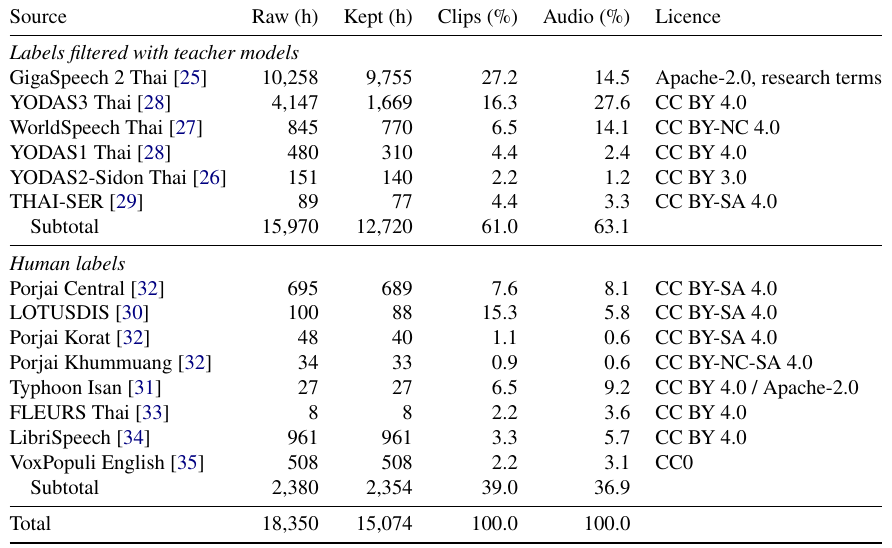}
\end{table}

\begin{table}[!htbp]
\centering
\caption{Label selection by source. \(L\) is the transcript shipped with the corpus, and \(T_1\) and \(T_2\) are the teacher transcripts. Conditions are tried from top to bottom within a row group, and a clip that meets none of them is dropped.}\label{table:2}
\includegraphics[width=\linewidth]{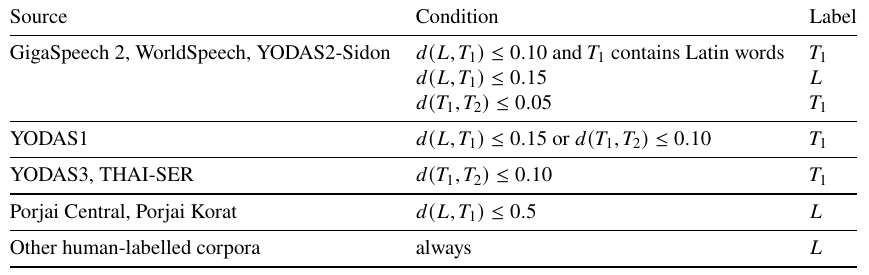}
\end{table}

\subsection{Spelling normalisation}

Some of the most frequent words in spoken Thai have a standard and a colloquial spelling, and the sources disagree on which to use. In GigaSpeech 2 the question particle is almost always written \thai{ไหม} (about 281,000 occurrences of the character sequence, against 249 of \thai{มั้ย}), and the third-person pronoun is usually \thai{เขา} and rarely \thai{เค้า}. The teachers are inconsistent: in their YODAS3 transcripts 68\% of the question particles and 57\% of the pronouns have the colloquial form. Trained on such a mixture, the model would have to infer the spelling from the acoustic character of the source. Section 6.4 tests whether this matters for accuracy.

We therefore rewrite \thai{มั้ย} as \thai{ไหม}, \thai{เค้า} as \thai{เขา} and \thai{อ่ะ} as \thai{อะ} in the filtered labels, with an exception list for unrelated words that contain the same characters. The last pair is less clear-cut than the other two, because GigaSpeech 2 itself uses both forms often, and about half of the clips changed by the rule come from that corpus. Overall the rule alters 1.7\% of the filtered clips, rising to 13\% in YODAS3 and 24\% in THAI-SER. Human transcripts are not modified, even in LOTUSDIS, where the colloquial spellings dominate. We settled on these rules by looking at training labels and at our development sets, including the lecture proxy described in Section 5.2.

\begin{figure}[!htbp]
\centering
\includegraphics[width=0.96\linewidth]{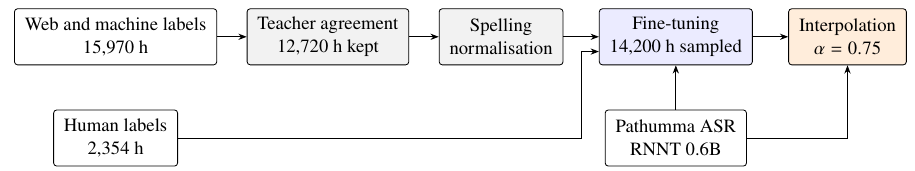}
\caption{Training procedure. The Pathumma checkpoint initialises fine-tuning and is used again in the interpolation.}\label{figure:2}
\end{figure}

\subsection{Overlap with the test sets}

We checked the training data against all 38,494 test clips. Training clips whose spoken-form transcript equals a test reference of at least 12 characters were removed. No LOTUSDIS session and no FLEURS \cite{r33} sentence is shared between training and test. The official GigaSpeech 2 test identifiers cannot be mapped to training recordings, so for that corpus we depend on an audio search, which found no match.

For the audio search we computed landmark fingerprints of all 12.5 million Thai training and validation clips and matched them against every test clip. As a control we re-encoded 235 excerpts of test clips and searched for them in the same way; 232 were found. In the real data, one test clip, a television rating announcement, also occurs in YODAS3, and 10 others share a jingle or an ambiguous stretch of 1 to 3 seconds with a training clip. We removed all the training clips involved. The whole procedure discarded 2.6 hours. A last text comparison on the final training set turned up one further match of 12 characters, which is still in the data.

Two forms of exposure could not be removed. The 114 speakers of the Isan test set all appear in the official training split of that corpus, and the training data of Pathumma are unpublished, so the starting model may have seen test recordings.

\section{Training}

\subsection{Fine-tuning}

\hyperref[figure:2]{Figure 2} summarises the procedure. We train all parameters with the transducer loss for 19,199 steps. A step covers about 2,700 s of audio, so the model sees about 14,200 hours in total. The optimiser is AdamW \cite{r36} with \(\beta_1\) = 0.9, \(\beta_2\) = 0.98 and weight decay \(10^{-3}\). The learning rate rises to \(10^{-4}\) over 1,000 steps and then follows a cosine schedule down to \(10^{-6}\). Gradients are clipped at 1.0, and we train in bfloat16 mixed precision. For augmentation we use speed perturbation, SpecAugment \cite{r37}, room impulse responses \cite{r38} on 30\% of the clips, additive noise at 5 to 30 dB on 25\%, and Opus compression on 5\%. We keep an exponential moving average of the weights with decay 0.9995, evaluate it every 1,000 steps, and retain the checkpoint with the lowest validation CER, which was the one at step 19,000. Training took 5.2 hours on three NVIDIA H200 GPUs that were also serving other jobs. Transcribing the data with the two teachers cost another 19 GPU-hours.

\begin{figure}[!htbp]
\centering
\includegraphics[width=0.96\linewidth]{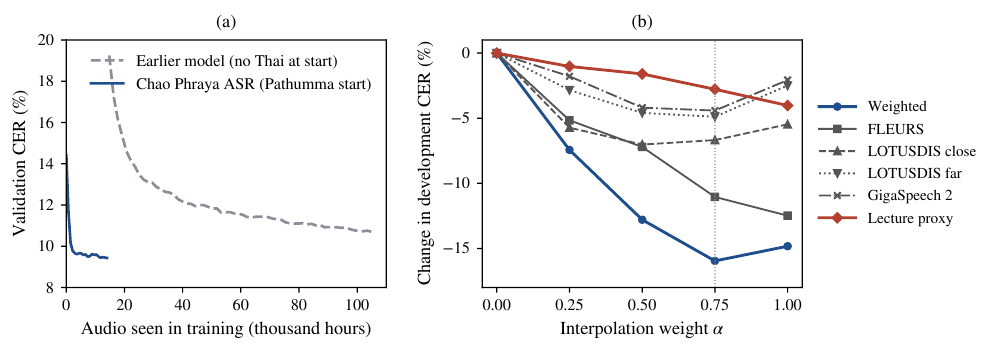}
\caption{(a) Validation CER during training, measured with transducer decoding on moving-average weights. The first point of the solid curve was taken after 30 warm-up steps. The dashed curve is the first stage of the earlier model, shown once it falls below 20\%. (b) Relative change in development CER as a function of \(\alpha\). The dotted line marks the released model. Isan is off the scale, at \(-67\)\% for \(\alpha\) = 0.75 and \(-69\)\% for \(\alpha\) = 1.}\label{figure:3}
\end{figure}

\subsection{Weight interpolation}

Fine-tuning may erase things that the starting model did well. Following WiSE-FT \cite{r16}, we interpolate

\begin{equation}\theta_\alpha = \alpha\theta_{\mathrm{ft}}+(1-\alpha)\theta_{\mathrm{start}},\quad \alpha\in\{0,0.25,0.5,0.75,1\},\label{eq:interp}\end{equation}

and choose \(\alpha\) on development data. We fixed the selection rule before training this model. Among candidates whose CER on a lecture proxy is no more than 0.5 points worse than that of the starting model, it takes the one with the lowest weighted CER over five development sets (2,618 clips). TVSpeech has no development set, and the weights of Section 6.1 are renormalised to account for this. The proxy consists of 11 online lectures from YODAS, 2.34 hours in all, which we held out of training together with related videos. Its references are uploader captions, which we did not verify. The candidate list also contained the last training checkpoint with \(\alpha\) = 0.25 and \(\alpha\) = 0.5. The rule selected \(\alpha\) = 0.75 (Fig. 3b).

\subsection{An earlier model}

Before adopting this recipe we had trained a model of about the same size from Parakeet TDT 0.6B v3 \cite{r39}, a multilingual checkpoint that does not cover Thai. That model has a new Thai and English tokeniser and a token-and-duration transducer \cite{r40} with an auxiliary CTC head. It used the same filtered data without spelling normalisation, different source weights, and room impulse responses on 20\% of the clips. It saw about 106,000 hours of audio in a first stage and 7,000 in a second, at a cost of about 130 GPU-hours. The selection rule chose an equal average of the two stages, decoded with the CTC head. We report its results for reference. Since it differs from the released model in several respects besides the initial weights, the comparison between them does not isolate the effect of the starting point.

\Needspace{8\baselineskip}
\section{Experiments}

\subsection{Setup}

We follow the protocol of the Thai ASR Leaderboard \cite{r5} on its six public test groups: FLEURS Thai (read speech), the Typhoon Isan set (dialect), TVSpeech \cite{r41} (television), GigaSpeech 2 Thai (online video), and LOTUSDIS meetings recorded with close and with far microphones. The Isan set gives two transcripts for each clip, one in Isan spelling and one in standard Thai spelling, and like the leaderboard we score against the Isan spelling. References and hypotheses are converted to spoken form, spaces and punctuation are deleted, and edit counts are pooled within each group. The weighted CER combines the groups with weights 0.15, 0.15, 0.175, 0.175, 0.25 and 0.10 in the order just given. These are the weights that the leaderboard used when it had six groups, and the VISAI report uses them too \cite{r1}. The current leaderboard adds a seventh group of private lectures with weight 0.25, which we cannot run ourselves. Section 6.3 reports the leaderboard's own evaluation of our models.

For other systems we quote the scores published on the leaderboard on 16 December 2026. To verify our scoring we also ran Pathumma and VISAI OpenSpeech ourselves and obtained weighted CERs of 14.55 and 13.47, against published values of 14.49 and 13.48. Confidence intervals are from a paired bootstrap \cite{r42} with 5,000 replicates. Clips from the same recording are not independent, so we resample recordings for GigaSpeech 2 (32), videos for TVSpeech (18), speakers for Isan (114) and meetings for LOTUSDIS (11). The intervals do not reflect variation between training runs, which we examine in Section 6.4.

\begin{figure}[!htbp]
\centering
\includegraphics[width=0.96\linewidth]{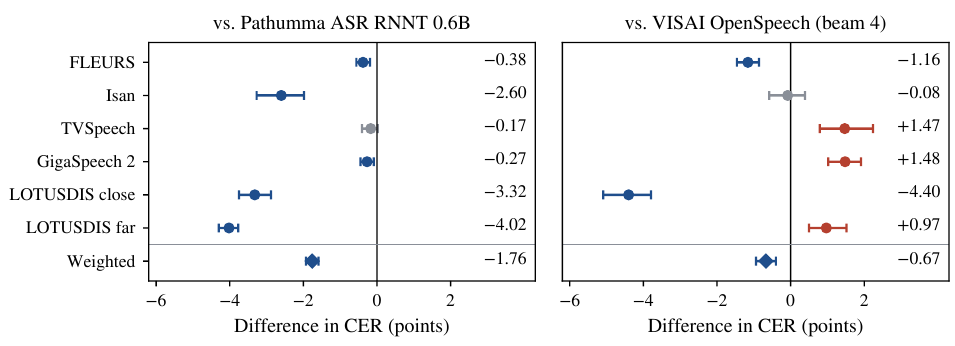}
\caption{Difference in CER between Chao Phraya ASR and two systems that we ran ourselves, with 95\% bootstrap intervals. Negative values favour Chao Phraya ASR.}\label{figure:4}
\end{figure}

\subsection{Thai results}

\hyperref[table:3]{Table 3} shows the results. Chao Phraya ASR has a weighted CER of 12.80\% and is better than its starting model on every group. The gain is uneven. CER falls from 18.76\% to 15.45\% on close-microphone meetings, from 48.13\% to 44.11\% on far-microphone meetings and from 7.44\% to 4.83\% on Isan, and these three groups contribute 92\% of the weighted improvement. On read speech, television and online video the model gains between 0.17 and 0.38 points, and for TVSpeech the interval (\(-0.41\) to +0.02) includes zero. The groups that improve most are those for which closely matched training data exist: we train on the official training splits of Isan and LOTUSDIS, as well as those of FLEURS and GigaSpeech 2.

Much of the remaining error on Isan is a matter of spelling. The Isan corpus provides a standard Thai spelling next to the Isan one, and our training labels take the standard spelling, so the model writes many dialect words the way Central Thai would (\hyperref[table:5]{Table 5}). Scored against the standard-spelling transcripts, its Isan CER would be 2.33\% instead of 4.83\%. All figures in this paper follow the leaderboard and use the Isan spelling.

\hyperref[figure:4]{Figure 4} compares the model with VISAI OpenSpeech. Ours is better on FLEURS and close-microphone meetings, level on Isan, and worse on TVSpeech and GigaSpeech 2. On far-microphone meetings it is worse than VISAI OpenSpeech with beam search and equal to it with greedy decoding. The weighted difference is \(-0.67\) points against beam search (\(-0.94\) to \(-0.40\)) and \(-0.98\) against greedy decoding (\(-1.33\) to \(-0.66\)). Among open offline systems, OpenThai2.1 ASR Offline (11.41\%) and Pruksa v3.0 (12.10\%) have lower published scores than ours. So do five commercial systems, four of them versions of Chinda ASR Pro. The best is Chinda ASR Pro v2.11 at 10.02\%. Two of the streaming systems on the leaderboard, which \hyperref[table:3]{Table 3} omits, are also ahead: Paxa Transcribe v1 (10.78\%) and Pruksa v3.0 (12.26\%). On Isan, OpenThai2.1 ASR Offline (2.52\%) and Pruksa v3.0 (3.61\%) are well ahead of us, as are five of the services (2.07\% to 3.43\%). Quantising the weights to int8 raises the weighted CER slightly, from 12.80\% to 12.84\%.

\begin{table}[!htbp]
\centering
\caption{CER (\%) on the six public Thai test groups. The published scores cover selected offline systems as of 16 December 2026, including the leaderboard's own run of our released models (board run). The lowest value in each column is in bold, our baseline runs and the edge model of Section 6.7 excepted. OpenThai2.1 ASR Offline, Pruksa and VISAI OpenSpeech were scored with beam search. n/r: not reported.}\label{table:3}
\includegraphics[width=\linewidth]{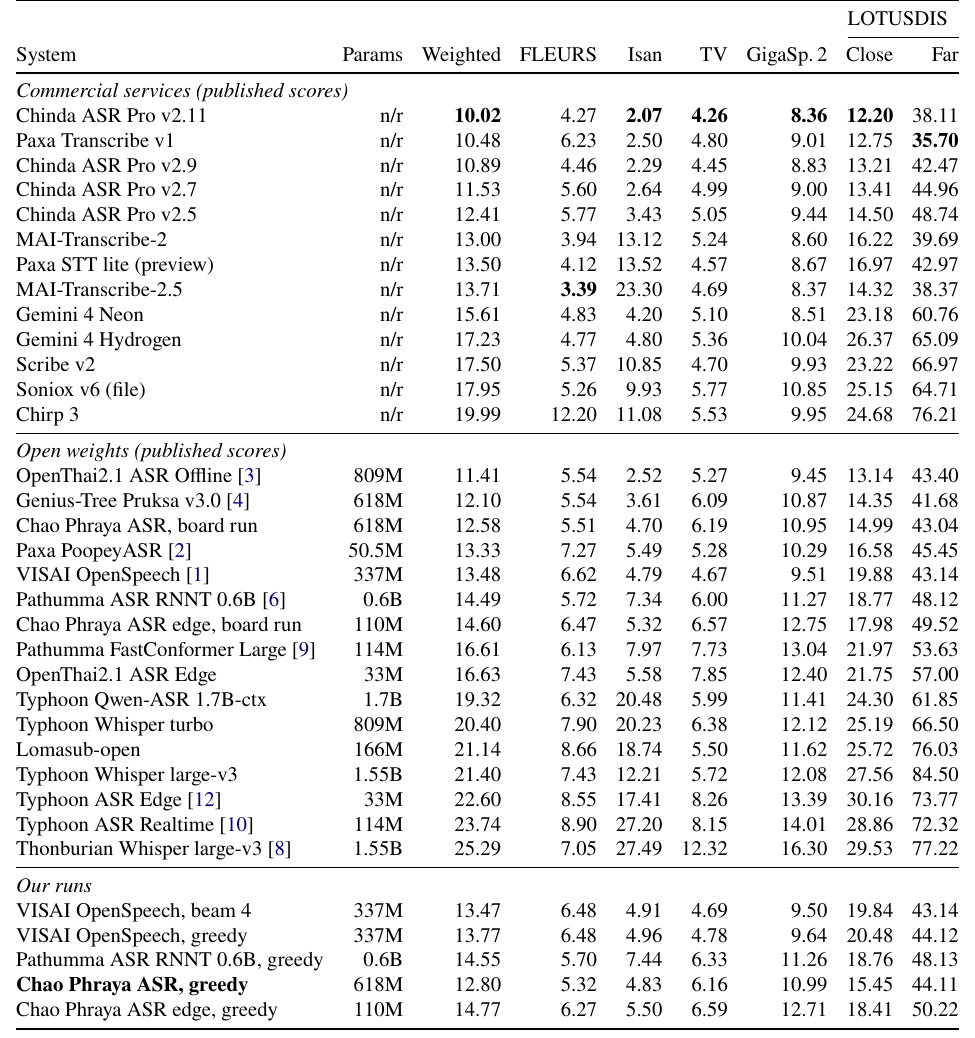}
\end{table}

\begin{table}[!htbp]
\centering
\caption{CER (\%) of the starting, fine-tuned and interpolated weights, of a second run of the same recipe, of runs with one change to it, and of the earlier model of Section 5.3. Averaged: interpolated with \(\alpha\) = 0.75. Development and lecture-proxy scores are on our own sets.}\label{table:4}
\includegraphics[width=\linewidth]{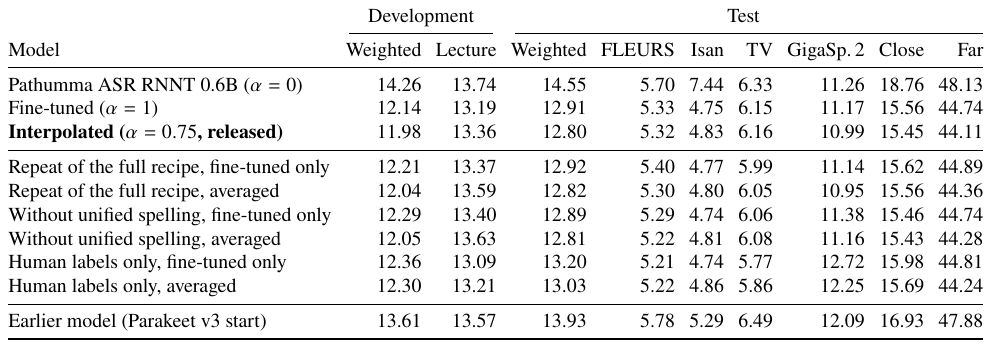}
\end{table}

\subsection{Evaluation by the leaderboard}

The maintainers of the leaderboard evaluated both released models from the published checkpoints, and the results appeared on 16 December 2026. Lecture recordings were cut at pauses into pieces of at most 28 s, as our transcription script does. On the six public groups their run of the large model gives 12.58\%, against 12.80\% in our scoring. Most of the difference is on the meeting groups, where their CER is 0.46 and 1.07 points lower, while on FLEURS it is 0.19 points higher; we have not traced the cause. On the private lecture group the model has a CER of 22.41\%, or 17.32\% after the leaderboard's spelling dictionary is applied, far above the 13.36\% of our lecture proxy. Its index over all seven groups is 15.28\%, which places it 11th of 62 systems and third among the 32 open ones, after OpenThai2.1 ASR Offline and Pruksa v3.0. The edge model ranks 19th with 17.68\%.

\subsection{Contribution of the training decisions}

Nearly all of the improvement comes from fine-tuning, which brings the weighted CER from 14.55\% to 12.91\% (\hyperref[table:4]{Table 4}). Interpolation contributes about 0.1 points more. It helps on GigaSpeech 2 and far-microphone meetings and costs 0.08 points on Isan.

To see how far the scores move when nothing is changed, we trained the full recipe a second time. Data order and augmentation are not seeded, so two runs do not give the same weights. The repeat reaches 12.82\% after interpolation, 0.02 points higher than the released model (95\% interval for the difference \(-0.03\) to +0.07). Single groups vary more. Far-microphone CER is 0.24 points higher in the repeat, close-microphone CER 0.12 points higher and TVSpeech 0.11 points lower, and for the two meeting groups the bootstrap interval after interpolation excludes zero even though the recipe is the same. The lecture proxy differs by 0.23 points. One repeat gives only a rough idea of this variation, so below we compare each changed run with both full runs when we discuss single groups. The released model is the first run, and the repeat played no part in choosing it.

Two further runs change one part of the recipe each and keep everything else, including the schedule, the rule for choosing the checkpoint and \(\alpha\) = 0.75. We fixed the plan for all three runs before starting them. The first uses only the corpora with human transcripts, at the same relative weights. They amount to 2,354 hours, of which 885 are Thai. The small corpora are repeated many times, and validation CER was lowest already at step 6,000, so that checkpoint is used. Its weighted CER after interpolation is 13.03\%, which means that the human labels alone give about 1.5 of the 1.76 points gained over Pathumma. Adding the 12,720 machine-labelled hours lowers the CER by another 0.23 points (95\% interval 0.10 to 0.36), or 0.21 points if the repeat is taken instead (0.07 to 0.34). The benefit is concentrated on GigaSpeech 2, where the CER falls from 12.25\% to 10.99\%, and some of it may come from training on the same corpus that the test set is drawn from. The difference on close-microphone meetings, 0.24 points against the released model and 0.13 against the repeat, is too close to the variation between runs to interpret. TVSpeech moves in the other direction, from 5.86\% to 6.16\% (6.05\% in the repeat), but with 18 videos both intervals include zero.

The second run leaves the spelling of the filtered labels as it was. It reaches 12.81\%, a difference of 0.01 points from the released model, and the 95\% interval (\(-0.06\) to +0.03) includes zero. The repeat differs from it by the same amount. On GigaSpeech 2 unified spelling does lower the CER, by 0.17 points in the released model (0.08 to 0.26) and 0.21 in the repeat (0.10 to 0.31), while the two full runs are within 0.04 points of each other there. With unified spelling FLEURS is 0.10 and 0.08 points worse; the first interval just reaches zero and the second includes it. The rule changes 1.7\% of the filtered clips, or about 6\% of those drawn during training, so a large effect was not to be expected. Consistent spelling may still be preferable to a reader, but it does not improve the weighted score.

The earlier model, trained from a checkpoint without Thai, reached 13.93\% after more than 106,000 hours of sampled audio. Fine-tuning from Pathumma passed its best validation CER within the first 2,000 of 19,199 steps (Fig. 3a) and ended 1.13 points lower on the test sets for about one eighth of the compute. The tokeniser, loss, source weights and spelling rules also changed between the two, so we cannot attribute the whole difference to the starting point.

\begin{figure}[!htbp]
\centering
\includegraphics[width=0.96\linewidth]{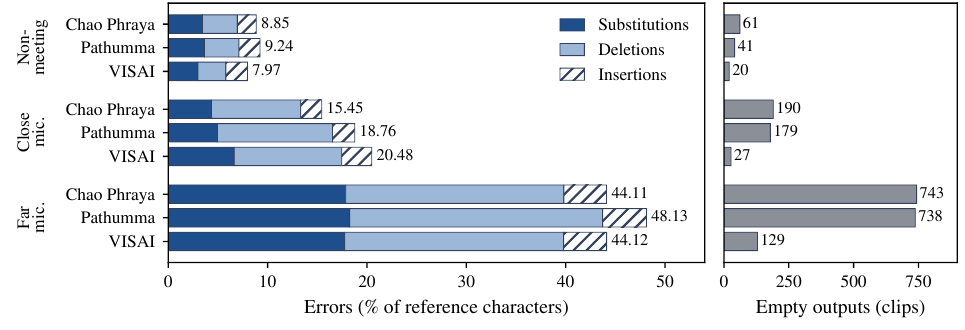}
\caption{Left: error types as a percentage of reference characters. Right: number of clips with an empty output. All systems use greedy decoding. Full counts are in \hyperref[table:8]{Table 8}.}\label{figure:5}
\end{figure}

\subsection{Error analysis}

\hyperref[figure:5]{Figure 5} breaks the errors down by type. On far-microphone recordings about half of our errors are deletions. We also count three kinds of failure: empty outputs, runaway outputs longer than twice the reference plus 10 characters, and loops, in which a unit of 4 to 60 characters occurs at least three times in a row although the reference has no such repetition. The last two definitions are adapted from the VISAI report \cite{r1}, and the counts are not directly comparable with those given there.

Looping is rare, with 26 cases for our model and 45 for VISAI OpenSpeech with greedy decoding. Empty outputs are more of a problem. Our model returns nothing for 994 clips, of which 743 are far-microphone recordings, whereas VISAI OpenSpeech does so for 176. Pathumma has nearly the same number (958), so the behaviour was inherited and fine-tuning did not correct it.

\hyperref[table:5]{Table 5} gives an example from each group except FLEURS. In the Isan clip Pathumma mishears the first word and several others. Our model hears the words correctly but writes three of them in standard Thai spelling, each one character away from the Isan spelling of the reference, while VISAI OpenSpeech keeps two of the three in Isan spelling. In both meeting clips much of the error count is due to an English word that the reference writes in Latin script. All three systems write it in Thai script in the close-microphone clip. In the far-microphone clip only VISAI OpenSpeech recognises it, also in Thai script, while the other two output a different Thai word.

\begin{table}[!htbp]
\centering
\caption{Example outputs, one clip per test group. Substituted and inserted text is underlined, and an asterisk marks a deletion. Errors are counted in characters. From the clips of 25 to 60 characters on which Pathumma makes an error, we show the one with the median change in error count. FLEURS is omitted because the sentence is read twice in its median clip.}\label{table:5}
\includegraphics[width=\linewidth]{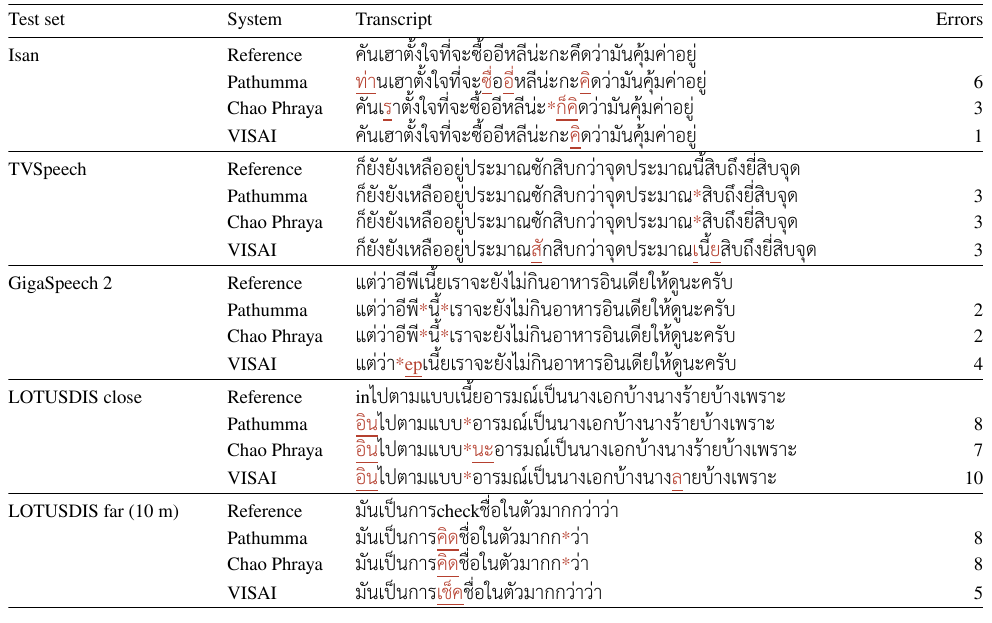}
\end{table}

\begin{table}[!htbp]
\centering
\caption{WER (\%) on seven English test sets of the Open ASR Leaderboard \cite{r43}. The upper block is copied from the VISAI report \cite{r1}; the lower block is our own runs. LS: LibriSpeech \cite{r34}.}\label{table:6}
\includegraphics[width=\linewidth]{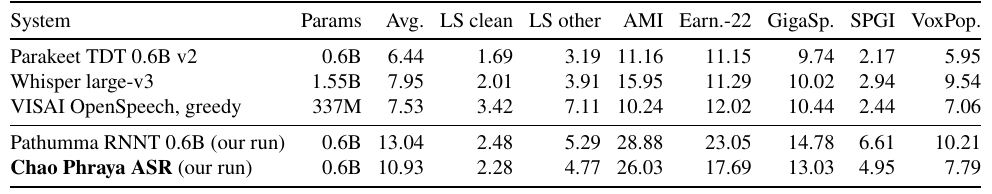}
\end{table}

\subsection{English}

English data make up about 5\% of the sampled clips and 9\% of the audio, and we include them so that the model can handle English terms in Thai speech. \hyperref[table:6]{Table 6} reports accuracy on English alone, scored with the Whisper normaliser \cite{r7}. The 1,027 utterances whose reference is empty or marked to be ignored are left out. The average WER drops from 13.04\% for Pathumma to 10.93\%, with an improvement on all seven sets and the largest one on Earnings-22. VISAI OpenSpeech with greedy decoding is ahead on average (7.53\%), and its lead is widest on AMI meetings (10.24\% against 26.03\%). Ours is better on LibriSpeech and close on VoxPopuli, but we train on the training splits of both, and we did not check the English test sets for overlap. For purely English audio other models are a better choice.

\begin{table}[!htbp]
\centering
\caption{Speed on 200 development clips with a mean length of 5.6 s. Latency is for one request at a time. GPU: one H200, also with batches of 64 clips. CPU: 8 threads on a shared Intel Xeon Platinum 8558P server, with int8 ONNX weights in sherpa-onnx \cite{r45}. \(\times\)RT: seconds of audio per second of computation.}\label{table:7}
\includegraphics[width=0.78\linewidth]{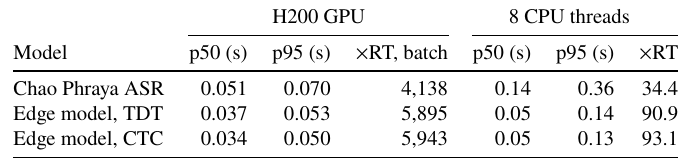}
\end{table}

\subsection{A small model for CPUs}

The edge model has 110M parameters and is meant for machines without a GPU. It is a FastConformer with 17 blocks of dimension 512. The encoder starts from Parakeet TDT-CTC 110M \cite{r44}, an English model, and the decoders are trained from scratch for the 2,048-token Thai and English vocabulary of our earlier model. Training uses a token-and-duration transducer with an auxiliary CTC loss of weight 0.3. The data come from the same sources. The machine labels were selected again with the second-stage checkpoint of the earlier model (Section 5.3) as \(T_1\) and Pathumma ASR RNNT 0.6B as \(T_2\), which leaves 15,242 hours. Clips that overlap with the test sets were removed as before, but the spelling was not normalised. The model heard about 130,600 hours in a first stage and 7,000 in a second, for about 96 GPU-hours. The rule of Section 5.2 chose an average with weight 0.75 on the first stage and 0.25 on the second, decoded with the CTC head.

Its weighted CER is 14.77\% (last row of \hyperref[table:3]{Table 3}), 1.97 points behind the large model and 0.22 points behind Pathumma ASR RNNT 0.6B, which is more than five times its size. It is better than Pathumma on Isan and slightly better on close-microphone meetings, and worse on the other four groups. The gap to the large model is widest on meetings, with 18.41\% on close and 50.22\% on far microphones. Among the open models of similar size it is better than Pathumma FastConformer Large (16.61\%), but PoopeyASR, with less than half the parameters, has a published score of 13.33\%. The edge model is ahead of PoopeyASR on FLEURS, level with it on Isan and behind it on the other four groups.

\subsection{Speed}

\hyperref[table:7]{Table 7} gives latency and throughput. On 8 CPU threads the large model needs 0.14 s for a typical clip and the edge model 0.05 s. The difference is smaller on a GPU. The server was shared with other jobs during the measurement, so the figures are indicative. Quantising the edge model to int8 leaves its weighted CER at 14.77\%.

\section{Limitations}

Far-field speech is the main weakness of the model: with microphones at 3 and 10 m the CER is 44.11\%, and 7\% of the outputs are empty. Five of the six test groups, all except TVSpeech, come from corpora whose training splits we use, so accuracy on other kinds of recordings may be lower than \hyperref[table:3]{Table 3} suggests. On our own lecture proxy the CER improves only from 13.74\% to 13.36\% (13.59\% in the repeated run), and on the private lecture set of the leaderboard it is 22.41\% (Section 6.3), so the proxy is a poor guide to that set. Our Isan training labels use standard Thai spelling, whereas the leaderboard expects the Isan spelling, which costs about 2.5 points on that group. Training on the Isan spelling may recover much of this, but we have not tried it. The LOTUSDIS test set contains just 11 meetings, and its scores therefore depend on few speakers and rooms. The Khummuang part of Porjai entered training without the check for misaligned clips. When we later transcribed it with Pathumma and with our model, both had a CER above 50\% on 1,130 of its 24,176 training clips (1.6 h). Some of these are cut off or carry the transcript of another sentence, but we did not listen to all of them. The whole Khummuang part is 0.6\% of the sampled audio, and we did not measure the effect on the results. Each change to the recipe was tested with one training run, and the full recipe was trained only twice, so small differences between recipes cannot be resolved. We did not train on unfiltered labels, so the effect of the filter itself is unknown.

The model produces no punctuation, timestamps or speaker labels, and almost never writes digits or capital letters. Some of the training corpora have non-commercial or research-only terms. The weights are released under CC BY-NC-SA 4.0 and are not intended for commercial use.

\section{Conclusion}

Fine-tuning an open Thai transducer on filtered public speech for 16 GPU-hours reduced its weighted CER on six public test sets from 14.55\% to 12.80\% with greedy decoding. The improvement is concentrated in meeting and dialect speech, where matched and labelled training data are available, and most of it can be had from the 2,354 human-labelled hours alone. Television and online video improved by less than 0.3 points, and on far-field recordings the model still has a CER of 44.11\% and often returns no output, as the starting model did.

\section*{Acknowledgements}

The H200 server used in this work was made available by Kritpawit Soongswang. We thank NECTEC for releasing the Pathumma models, the creators of the corpora in \hyperref[table:1]{Table 1}, and the maintainers of the Thai ASR Leaderboard. The models were trained with NVIDIA NeMo \cite{r46} and Lhotse \cite{r47}, and the release also supports Hugging Face Transformers \cite{r48} and sherpa-onnx \cite{r45}. Generative AI tools were used to help write code and to draft and edit this manuscript. The authors take full responsibility for its content.

%% file: appendix.tex
\appendix
\section{Use of test results during development}

The test sets are public and we looked at test scores at several points in the project. This appendix lists them so that readers can judge how far our choices may have been adapted to the tests.

Checkpoints, interpolation weights and the decoding head were chosen on development data, and the learning rate was not tuned on test data. We wrote the selection rule after seeing test scores of the earlier model and before training the released one. The released model was selected before it was decoded on the test sets. It has since been decoded twice in full precision, with identical results, and once in int8. The scores of the fine-tuned weights and of the ablation runs in Table 4 were computed after the selection and did not change it. Those of Pathumma and of the earlier model were known before training. For the earlier model, we had seen a test score of the CTC head before adding that head to the list of candidates. We also logged test scores of intermediate checkpoints every few hours while training the earlier model and the edge model. The candidates and the selection rule for the edge model were the same as for the earlier one. The plan for the ablation runs in Table 4 was written before they started, and no released model was changed because of them. Until the leaderboard published its evaluation of our models, our scorer counted an Isan output against whichever of the two reference spellings was closer. With that rule the released model had 2.31\% on Isan and 12.42\% overall. The leaderboard's Isan score of 4.70\% led us to adopt its rule, and every test figure in this paper, including those of the baselines we ran, uses it. Our Isan development set has only the standard spelling, so no development score and none of the choices made with them changed.

Some decisions were informed by test results. We chose to start again from Pathumma after seeing the test scores of the earlier model and the published scores of Pathumma and its derivatives. The higher sampling weights for meetings and Isan and the more frequent use of room impulse responses were also set after that point. Before training the released model we decoded the test sets with Pathumma in five other configurations, covering greedy decoding, beam search and language-model fusion (14.05\% to 14.39\%), and with VISAI OpenSpeech. The transcript conventions, such as writing English words in Latin script, and the weights of our development index follow the leaderboard.

The leaderboard website displays a sample of its private lecture set and a spelling dictionary. We downloaded both early in the project, deleted them, and did not use them. Apart from the transcripts distributed with GigaSpeech 2 and YODAS2-Sidon and the output of the two Pathumma teachers, no output of another recogniser was used to train the large model. The edge model was also trained on labels written by our earlier model (Section 6.7).

\Needspace{205pt}
\section{Error counts}

\begin{table}[H]
\centering
\caption{Substitutions (S), deletions (D) and insertions (I) as a percentage of reference characters, and number of failures among the 38,494 test outputs.}\label{table:8}
\includegraphics[width=.93\linewidth]{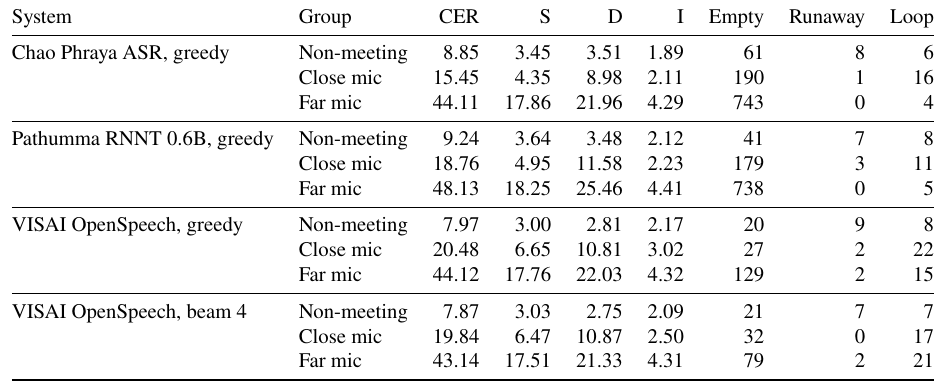}
\end{table}